\documentclass{midl} 

\usepackage{booktabs}
\usepackage{multirow}
\usepackage{bm}
\usepackage{adjustbox}
\usepackage{tikz}
\usetikzlibrary{arrows.meta,calc,decorations.pathreplacing}
\jmlrvolume{-- Under Review}
\jmlryear{2027}
\jmlrworkshop{Full Paper -- MIDL 2027 submission}
\editors{Under Review for MIDL 2027}

\title[MaTwin: SPDE-uncertain digital twin for truncated CTP]{MaTwin: A Digital Twin with Physics-Structured Discrepancy Learning and Mat\'ern SPDE Uncertainty for Truncated CT Perfusion in Ischemic Stroke}

\midlauthor{%
\Name{Quang-Anh {N. D.}\nametag{$^{1}$}} \orcid{0009-0003-1353-3367} \Email{q.d.nguyen@mdx.ac.uk}\\
\addr $^{1}$ LDTRC, Middlesex University, UK\\
\Name{Anh Duong Tran\nametag{$^{2}$}} \orcid{0009-0007-1666-2622} \Email{23070589@vnu.edu.vn}\\
\addr $^{2}$ Vietnam National University, Vietnam\\
\Name{Trang H. Hoang\nametag{$^{1,3}$}} \orcid{0000-0002-5475-8138} \Email{thhoang@ualberta.ca}\\
\addr $^{3}$ University of Alberta, Canada\\
\Name{Huan X. Nguyen\nametag{$^{1,4}$}} \orcid{0000-0002-4105-2558} \Email{h.nguyen@mdx.ac.uk}\\
\addr $^{4}$ VinUniversity, Vietnam
}

\newcommand{\Tmax}{T_{\max}}
\newcommand{\ours}{MaTwin}
\newcommand{\MTT}{M}
\newcommand{\vox}{v}
\newcommand{\reg}{r}
\newcommand{\R}{\mathbb{R}}

\newcommand{\Vh}{V_{\mathrm{hyp}}}
\newcommand{\Vc}{V_{\mathrm{core}}}
\newcommand{\CRPS}{\mathrm{CRPS}}
\newcommand{\ind}{\mathbb{1}}

\begin{document}

\maketitle

\begin{abstract}
Truncating CT perfusion (CTP) acquisitions to 25 to 35\,s lowers radiation dose and speeds up triage, but it breaks the deconvolution used by clinical software. The hypoperfused volume, tissue whose time to maximum of the residue function ($\Tmax$) exceeds 6\,s, decides thrombectomy eligibility and is then wrong by a median of 61\,ml at 25\,s. We propose \ours{}, a digital twin that recovers these volumes while every map remains the output of a hemodynamic model with a voxel-level twin corrected by a small network that acts only on its delay, dispersion and transit time. The error of these corrections is modelled in parameter space by a Mat\'ern random field, sampled as the solution of a stochastic partial differential equation on the CT grid, and volume intervals are calibrated conformally. On ISLES'24 (149 patients), \ours{} lowers the median hypoperfused-volume error from 41.4\,ml (clinical deconvolution) and 49.2\,ml with HemoPIC to 13.7\,ml, and on the external ISLES'18 cohort (94 patients) from 4.67 and 7.46\,ml to 1.63\,ml. Every map stays interpretable, since each correction is a change of delay, dispersion or transit time, and the Mat\'ern error model gives the best 90\% interval score of the variants we tested on both cohorts and raises the voxel-level $\Tmax$ coverage to 0.83 and 0.62.
\end{abstract}


\section{Introduction} \label{sec:intro}
Every minute of an untreated large-vessel stroke destroys an estimated 1.9 million neurons \cite{saver2006time}. Since the DAWN and DEFUSE-3 trials extended thrombectomy to 24 hours after onset \cite{nogueira2018dawn,albers2018defuse3}, CT perfusion (CTP) has become the gatekeeper for late-window treatment. The decision rests on two volumes. The hypoperfused volume is tissue with $\Tmax>6$\,s, where $\Tmax$, the time to maximum of the tissue residue function, is the delay at which the deconvolved residue peaks. It measures how late, and how dispersed, the contrast bolus reaches a voxel relative to the arterial input. The ischaemic core is tissue whose relative cerebral blood flow (rCBF) is below 30\%. Under DEFUSE-3, a patient qualifies with a core below 70\,ml, a hypoperfused-to-core ratio of at least 1.8 and a mismatch of at least 15\,ml. Both volumes are read from maps obtained by deconvolving each tissue time-attenuation curve with an arterial input function \cite{ostergaard1996svd,tran2026duopic}.

CTP scans the same slab repeatedly, and excess-dose incidents in brain perfusion CT prompted an FDA investigation \cite{wintermark2010fda}. Shorter acquisitions lower the dose, are less exposed to patient motion, and free the scanner sooner in a time-critical pathway. Deconvolution, however, assumes that the bolus has washed in and out within the acquisition window. That assumption fails first in slow-flow tissue, which is exactly the tissue that decides treatment, because there the curve is still rising when the acquisition stops. Even at 48\,s, two thirds of ischaemic-core curves are truncated and the core is overestimated by a median of 13\,ml \cite{borst2015acquisition}. At 25 to 35\,s a delayed territory may show no bolus arrival at all. Its $\Tmax$ is then misread, the hypoperfused volume can be wrong by more than 100\,ml, and the eligibility decision can change. Extrapolating the curve tail with a gamma variate \cite{thompson1964gamma} cannot recover a peak that was never observed. What is needed is a model that carries the observed wash-in to the full bolus passage, stays physically interpretable, and reports how far its volumes can be trusted.

\paragraph{Task.} For a patient we observe, on a voxel set $\Omega$ partitioned into $R$ anatomical regions, truncated tissue curves $\{y_\vox(t)\}_{\vox\in\Omega}$ for $t\in[0,L]$ with $L\in\{25,30,35\}$\,s, together with the arterial input $u(t)$. The goal is to predict the maps $\Tmax(\vox)$ and $\mathrm{rCBF}(\vox)$ that the clinical software would produce from the full-length acquisition, the volumes
\begin{equation}
\Vc=\Delta\!\sum_{\vox\in\Omega}\ind\!\left[\mathrm{rCBF}(\vox)<0.3\right],\qquad
\Vh=\Delta\!\sum_{\vox\in\Omega}\ind\!\left[\Tmax(\vox)>6\,\mathrm{s}\lor\mathrm{rCBF}(\vox)<0.3\right],
\label{eq:volumes}
\end{equation}
with $\Delta$ the voxel volume (the hypoperfused region contains the core), and a predictive distribution over $(\Vh,\Vc)$ whose $1-\alpha$ intervals cover the reference at the nominal rate. It must also show at voxel level where on the map the volume is uncertain.

\paragraph{Gaps in prior work.} Physics-informed perfusion models are attractive for truncated data because they describe the full bolus passage and can extrapolate beyond the cut. HemoPIC \cite{lee2026hemopic} fits a compartmental hemodynamic model per region by derivative-free search. It has no learned component and no uncertainty, does not address $\Tmax$ or truncation, and its compartment-level output cannot follow a lesion boundary. General physics-informed networks \cite{raissi2019pinn} and image-to-image networks can learn the mapping, but their outputs lose the parametric meaning that makes a twin auditable. Finally, no prior perfusion twin models the \emph{spatial} structure of its own error. Treating parameter errors as independent across voxels makes volume intervals far too narrow. Treating them as shared within anatomical regions, as hierarchical models commonly do, makes them too wide and, as we show, ranks patient uncertainty with the wrong sign.

\paragraph{Contributions.} (i) Interpretable voxel-level maps. \ours{} corrects the analytic $\Tmax$ of a truncation-aware, HemoPIC-based voxel twin with a three-layer MLP acting only on delay, dispersion and transit time, so every map is the hemodynamic model's output and every correction is a physical change. (ii) Spatial uncertainty in parameter space. A Mat\'ern field, sampled through an SPDE on the CT grid, carries the correlated error through the physics, with an amplitude selected by nested CRPS and SD-normalised conformal intervals. It reverses the sign of the SD-error correlation of a region-shared model ($-0.22\rightarrow0.44$) and improves volume CRPS and voxel coverage on both cohorts. (iii) Cross-fitted evaluation on ISLES'24 with external validation on ISLES'18, where \ours{} cuts the error of clinical deconvolution by about two thirds and of HemoPIC by about three quarters.

\section{Method} \label{sec:method}
\ours{} follows one principle, networks may decide which physical parameters the twin uses and how uncertain they are, but every map is computed by the twin's own equations. \figureref{fig:overview} shows the three stages. It starts from a voxel-level twin with HemoPIC's hemodynamics \cite{lee2026hemopic}, fitted to the truncated curves with a tempered Laplace posterior \cite{mackay1992laplace}. Its $\Tmax$ is an analytic function of delay, dispersion and transit time, so it extends past truncation without deconvolution. In (a), a small MLP corrects these three parameters per voxel and feeds them back into the same analytic $\Tmax$. In (b), their remaining error is modelled in parameter space as an independent voxel-level nugget plus a regional standard deviation whose shared part is spread by a Mat\'ern SPDE field. In (c), Monte Carlo draws combining twin-posterior samples, Mat\'ern-perturbed corrections and a three-model ensemble \cite{lakshminarayanan2017ensembles} pass through the same physics, and the volume intervals are calibrated conformally.

\begin{figure}[t]
\floatconts
  {fig:overview}
  {\caption{Overview of \ours{}. (a) A per-voxel MLP corrects the twin's delay, dispersion and transit time, and the maps follow from the analytic $\Tmax$. (b) The remaining error is modelled in parameter space, with a Mat\'ern SPDE field for its spatial correlation. (c) Monte Carlo draws pass through the same physics and give conformally calibrated volume intervals.}}
  {\includegraphics[width=\linewidth]{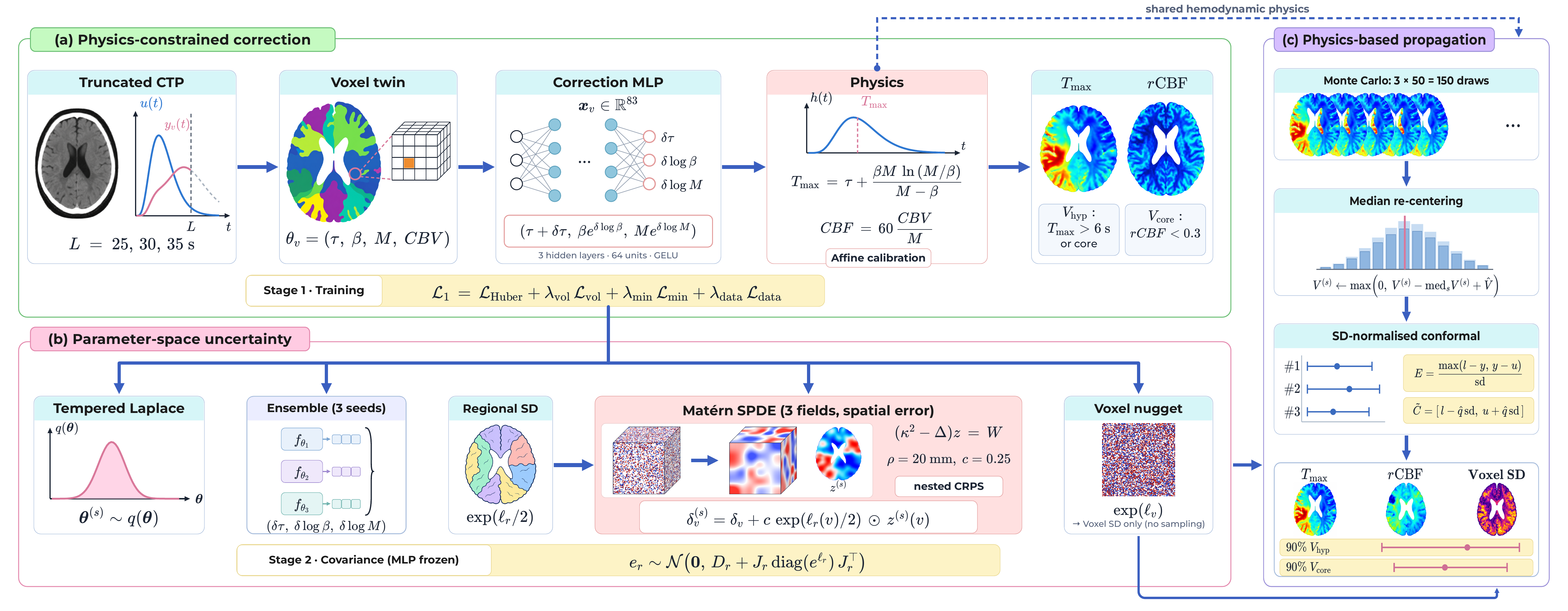}}
\end{figure}

\subsection{Preliminaries}
\label{sec:prelim}

\paragraph{Voxel-level twin.} We use the hemodynamic model of HemoPIC \cite{lee2026hemopic} at voxel resolution. HemoPIC's per-compartment $\Tmax$ cannot follow a lesion boundary, whereas here every voxel has its own delay, dispersion and transit time. With constant flow the model is linear and time-invariant, and the tissue curve is the arterial input dispersed by an exponential kernel of mean $\beta$, passed through an exponential residue of mean transit time $\MTT$, delayed by $\tau$ and scaled by the voxel CBF,
\begin{equation}
\begin{aligned}
C_\vox(t)&=\gamma\,\frac{\mathrm{CBF}_\vox}{60}\int_0^t u(t')\,h_\vox(t-t')\,dt',\\
h_\vox(s)&=\frac{\MTT_\vox}{\MTT_\vox-\beta_\vox}\left(e^{-(s-\tau_\vox)/\MTT_\vox}-e^{-(s-\tau_\vox)/\beta_\vox}\right)\quad(s\ge\tau_\vox),
\end{aligned}
\label{eq:twin}
\end{equation}
with $h_\vox(s)=0$ for $s<\tau_\vox$, $\mathrm{CBF}_\vox=60\,\mathrm{CBV}_\vox/\MTT_\vox$ and $\gamma$ a scanner constant. Setting $\partial_s h_\vox=0$ gives the peak of this unit-area kernel in closed form,
\begin{equation}
\Tmax(\vox)=\tau_\vox+t^\star(\beta_\vox,\MTT_\vox),\qquad
t^\star(\beta,\MTT)=\frac{\beta\,\MTT\,\ln(\MTT/\beta)}{\MTT-\beta},\qquad t^\star(\beta,\beta)=\beta.
\label{eq:tmax}
\end{equation}
Because \equationref{eq:tmax} depends only on wash-in parameters, the twin extrapolates past truncation without deconvolution and is differentiable in training. The two-exponential kernel is the simplest that separates bolus dispersion, which lengthens $\Tmax$ in collateral-fed territories, from transit. As clinically, $\Tmax$ is relative to the less-delayed hemisphere. The parameters carry a tempered Laplace posterior $q(\bm\theta)$ \cite{mackay1992laplace}, a regional offset propagated to voxels by linear responses plus independent voxel noise. It needs one curvature evaluation per fit and is tempered because a misspecified twin's curvature understates uncertainty.

\paragraph{Calibration and thresholds.} Twin maps are mapped to the reference scale by an affine calibration with length-specific offsets,
\begin{equation}
\tilde T_\vox=a_T\,\Tmax(\vox)+b_T+b_{T,\ell},\qquad \log\tilde r_\vox=a_C\log\mathrm{rCBF}(\vox)+b_C+b_{C,\ell},
\label{eq:cal}
\end{equation}
where $\ell$ indexes the scan length. The analytic and the deconvolution $\Tmax$ measure the same quantity on different scales, with a gap that depends on how much of the bolus was observed. The coefficients are fitted by iteratively reweighted Huber regression on training patients, which limits the influence of voxels where the reference maps fail, and refitted once the corrections are trained. Volumes follow \equationref{eq:volumes} applied to $(\tilde T,\tilde r)$.

\subsection{Physics-constrained parameter corrections}
\label{sec:corr}

The network input $\bm x_\vox\in\R^{83}$ concatenates 31 voxel features (15 twin state, 16 curve statistics) and 52 features of the voxel's region (24 twin, 28 observation), standardised on training data. Region features give context where the voxel own curve shows little bolus, and curve-only inputs were worse in the component screen of \appendixref{app:ablation}. The correction head is
\begin{equation}
\bm\delta_\vox=f_\phi(\bm x_\vox)-\frac{1}{|\Omega|}\sum_{\vox'\in\Omega}f_\phi(\bm x_{\vox'}),\qquad
f_\phi=W_4\circ\sigma\circ W_3\circ\sigma\circ W_2\circ\sigma\circ W_1,
\label{eq:head}
\end{equation}
an MLP with three hidden layers of width 64 and GELU activations $\sigma$, as a fourth layer did not help. Being per voxel rather than convolutional, it ties each correction to the voxel's physiology and region and leaves spatial structure to the physics and the error model. $W_4$ is initialised to zero, so training starts at the uncorrected twin, and the patient mean is removed because relative maps cannot observe a common shift. Dispersion and transit time are corrected on the log scale. The corrected parameters $(\tau_\vox+\delta\tau_\vox,\ \beta_\vox e^{\delta\log\beta_\vox},\ \MTT_\vox e^{\delta\log\MTT_\vox})$ pass through \equationref{eq:tmax} and \equationref{eq:cal}, so the network never outputs a map and each correction is interpretable on its own, for example a transit time underestimated by 20\%.

\subsection{Training objective}
\label{sec:loss}

Stage~1 trains the correction head on random voxel subsets of each training package (patient $\times$ scan length) by minimising
\begin{equation}
\begin{aligned}
\mathcal L_1={}&\underbrace{\mathcal H(\tilde T-T^{\mathrm{ref}})+\mathcal H(\log\tilde r-\log r^{\mathrm{ref}})}_{\text{reference fit}}
+\lambda_{\mathrm{vol}}\textstyle\sum_{k\in\{\mathrm{hyp},\mathrm{core}\}}\big|\hat V_{k}-V^{\mathrm{ref}}_{k}\big|\\
&+\lambda_{\min}\,\frac{1}{|\Omega|}\sum_\vox\lVert\bm\delta_\vox\rVert_2^2
+\lambda_{\mathrm{data}}\,\big[\mathrm{nMSE}_{\mathrm{corr}}-\mathrm{nMSE}_{\mathrm{twin}}\big]_+ ,
\end{aligned}
\label{eq:loss}
\end{equation}
where the Huber loss $\mathcal H$ limits the influence of reference artefacts, rCBF is fitted on the log scale because the core threshold is a ratio, and $\lambda_{\mathrm{vol}}=0.01$, $\lambda_{\min}=0.1$, $\lambda_{\mathrm{data}}=1$ were set in the component screen. The volume term uses straight-through counts \cite{bengio2013straight}, the hard count of \equationref{eq:volumes} forward and sigmoid-softened masks backward, $\mathrm{sigmoid}\big((\tilde T_\vox-6)/0.5\big)$ for $\Tmax$ and $\mathrm{sigmoid}\big((\log0.3-\log\tilde r_\vox)/0.1\big)$ for the core, combined as a soft union, so the gradient reaches only voxels near a threshold. The minimum-norm term lets the physics explain the data first, and the data-consistency term forbids corrections that raise the normalised squared error on the \emph{observed} frames above that of the uncorrected twin.

\subsection{Hierarchical error model in parameter space}
\label{sec:var}

Stage~2 freezes $f_\phi$ and fits the variance of the corrections, so the point maps are unchanged. A variance head $g_\psi$ (two hidden layers of width 64, input $\bm x_\vox$) gives a voxel log-variance $\bm\ell_\vox\in\R^3$, the \emph{nugget}, and a region head $g_\omega$ (one hidden layer of width 32, input $\bm z_\reg$) the log-variance $\bm\ell_\reg\in\R^3$ of an offset shared by the voxels of region $\reg$. The nugget captures voxel-specific misfit (noise, partial volume), which averages out of a volume, and the shared offset captures errors common to many voxels (the arterial input, the regional prior), which do not. With the finite-difference Jacobian $\bm j_\vox=\partial\tilde T_\vox/\partial\bm\delta_\vox$, the residuals $\bm e_\reg=(T^{\mathrm{ref}}_\vox-\tilde T_\vox)_{\vox\in\reg}$ of region $\reg$ are modelled as
\begin{equation}
\bm e_\reg\sim\mathcal N\!\left(\bm 0,\ D_\reg+J_\reg\,\mathrm{diag}(e^{\bm\ell_\reg})\,J_\reg^\top\right),\qquad
(D_\reg)_{\vox\vox}=s^2_{\mathrm{post},\vox}+\bm j_\vox^\top\mathrm{diag}(e^{\bm\ell_\vox})\,\bm j_\vox+\sigma^2_{\mathrm{ref}},
\label{eq:hier}
\end{equation}
where $J_\reg$ stacks the $\bm j_\vox^\top$, $s^2_{\mathrm{post},\vox}$ is the Monte Carlo variance of the twin posterior and $\sigma^2_{\mathrm{ref}}$ the noise of the reference software, and likewise for $\log\tilde r$. The Woodbury identity and the matrix determinant lemma reduce the exact negative log-likelihood of each region to a $3\times3$ system in $M_\reg=I+S_\reg J_\reg^\top D_\reg^{-1}J_\reg S_\reg$ with $S_\reg=\mathrm{diag}(e^{\bm\ell_\reg/2})$. The region term must be fitted jointly over each region's voxels, as a per-voxel likelihood cannot separate the two levels and let the regional SD of $\log\beta$ drift to implausible values.

\subsection{Spatially correlated error as a Mat\'ern SPDE field}
\label{sec:matern}

Give \equationref{eq:hier} gives the size of a region's shared error, not its spatial arrangement. A region-shared draw is perfectly correlated inside a region and uncorrelated across its boundary, which inflated the volume variance of large regions and anti-correlated the predicted SD with the error. In a Mat\'ern field the correlation instead decays smoothly with distance. A Gaussian field $z$ solving $(\kappa^2-\Delta)^{\alpha/2}z=\mathcal W$ on $\R^d$, with white noise $\mathcal W$, has Mat\'ern covariance of smoothness $\nu=\alpha-d/2$ and range $\rho=\sqrt{8\nu}/\kappa$ \cite{lindgren2011spde}. With $\alpha=2$ in $d=3$, $\nu=1/2$ and the covariance is exponential, so the error can change quickly across tissue boundaries, and the SPDE gives a range in millimetres and $O(n\log n)$ sampling on the $\sim\!8\times10^5$-voxel CT grid. We perturb the corrections as
\begin{equation}
\bm\delta^{(s)}_\vox=\bm\delta_\vox+c\,e^{\bm\ell_{\reg(\vox)}/2}\odot\bm z^{(s)}(\vox),
\label{eq:draw}
\end{equation}
with three independent unit-variance Mat\'ern fields $z^{(s)}_k$ ($\alpha=2$, $\rho=20$\,mm), one per corrected parameter as in the diagonal regional covariance of \equationref{eq:hier}, and a global amplitude $c$ selected as in \sectionref{sec:amp}. The range is fixed inside the 5 to 40\,mm span compared in \tableref{tab:range} of \appendixref{app:ablation} and only $c$ is tuned, as a shorter field and a smaller $c$ both shrink the volume variance. Each field is sampled exactly by filtering white noise, $\hat z(\bm k)=(\kappa^2+\lVert\bm k\rVert^2)^{-\alpha/2}\,\hat w(\bm k)$, with real FFTs on the CT grid ($220\times220\times16$ voxels at $1\times1\times5$\,mm, physical frequencies for the anisotropic spacing), zero-padded by about one range so that opposite edges stay uncorrelated, and rescaled to unit SD. The nugget is not sampled but added analytically to the voxel $\Tmax$ variance as $\bm j_\vox^\top\mathrm{diag}(e^{\bm\ell_\vox})\bm j_\vox$, since independent noise averages out of volumes.

\subsection{Predictive distribution, amplitude selection and calibration}
\label{sec:amp}

\paragraph{Sampling.} Algorithm~\ref{alg:predict} summarises inference, with each draw $s$ combines a twin-posterior sample $\bm\theta^{(s)}\sim q$, an ensemble member $m(s)$ (three seeds), and the Mat\'ern-perturbed corrections \equationref{eq:draw}, and it is pushed through \equationref{eq:tmax}, \equationref{eq:cal} and \equationref{eq:volumes}. Volume draws are re-centred on the point prediction $\hat V$ by their median, $V^{(s)}\leftarrow\max\big(0,V^{(s)}-\mathrm{med}_sV^{(s)}+\hat V\big)$, because thresholding a perturbed map shifts the volume even under zero-mean parameter noise. The median is used rather than the mean because volume draws are skewed by the threshold and by truncation at zero. The three sources of variation are complementary. The posterior covers the twin fit, the field the corrections, and the ensemble the optimisation variance of the network. We use $S=50$ draws per model (150 per patient), which gave better interval scores than the 20 used during development.

\begin{algorithm2e}[t]
\caption{Predictive volumes with calibrated intervals}
\label{alg:predict}
\DontPrintSemicolon
\KwIn{truncated curves $\{y_\vox\}$, arterial input $u$, twin fit and posterior $q$, ensemble $\{(f_{\phi_m},g_{\psi_m},g_{\omega_m})\}_{m=1}^3$, amplitude $c$, range $\rho$, conformal quantile $\hat q$, draws $S=50$ per model}
\KwOut{point volumes $\hat V$, interval $\hat C$, voxel $\Tmax$ mean and SD}
$\hat V\leftarrow$ volumes \equationref{eq:volumes} of the calibrated corrected twin, averaged over the ensemble\;
\For{$s\leftarrow1$ \KwTo $3S$}{
  $m\leftarrow$ ensemble member of draw $s$;\quad $\bm\theta^{(s)}\sim q$\;
  $\bm z^{(s)}\leftarrow$ three Mat\'ern fields by spectral filtering\;
  $\bm\delta^{(s)}_\vox\leftarrow f_{\phi_m}(\bm x_\vox)+c\,e^{\bm\ell_{\reg(\vox)}/2}\odot\bm z^{(s)}(\vox)$ for all $\vox$ \tcp*{\eqref{eq:head}, \eqref{eq:draw}}
  $\tilde T^{(s)},\tilde r^{(s)}\leftarrow$ \equationref{eq:tmax}, \equationref{eq:cal} with $\bm\theta^{(s)}$ and $\bm\delta^{(s)}$;\quad $V^{(s)}\leftarrow$ \equationref{eq:volumes}\;
}
$V^{(s)}\leftarrow\max(0,\,V^{(s)}-\mathrm{med}_sV^{(s)}+\hat V)$;\quad $l,u\leftarrow$ 5\%, 95\% quantiles;\quad $\mathrm{sd}\leftarrow\mathrm{std}_s V^{(s)}$\;
$\mathrm{Var}[\tilde T_\vox]\leftarrow\mathrm{var}_s\tilde T^{(s)}_\vox+\bm j_\vox^\top\mathrm{diag}(e^{\bm\ell_\vox})\bm j_\vox$ \tcp*{nugget}
\Return $\hat V$, $\hat C=[l-\hat q\,\mathrm{sd},\ u+\hat q\,\mathrm{sd}]$, voxel moments\;
\end{algorithm2e}

\paragraph{Proper scores.} For a Gaussian predictive distribution $\mathcal N(\mu,\sigma^2)$ and outcome $y$, the continuous ranked probability score is
\begin{equation}
\CRPS(\mu,\sigma;y)=\sigma\left[\zeta\left(2\Phi(\zeta)-1\right)+2\varphi(\zeta)-\pi^{-1/2}\right],\qquad \zeta=(y-\mu)/\sigma,
\label{eq:crps}
\end{equation}
and an interval $[l,u]$ at level $1-\alpha$ is scored by the Winkler (interval) score $W_\alpha=(u-l)+\tfrac{2}{\alpha}(l-y)\ind[y<l]+\tfrac{2}{\alpha}(y-u)\ind[y>u]$ \cite{gneiting2007scoring,winkler1972interval}. Both are strictly proper, so they reward sharpness only subject to calibration.

\paragraph{Nested CRPS selection of $c$.} The learned regional SD describes the error of a single region's offset. Spread over a correlated field it overstates the volume uncertainty, so we treat $c$ as a hyperparameter. We select it by CRPS rather than by coverage, because coverage is fixed afterwards by conformal calibration, and what remains to choose is the sharpness and ranking of the distribution. For each outer fold $k$,
\begin{equation}
c_k=\arg\min_{c\in\{0,0.25,0.5,1\}}\sum_{i\notin\mathcal F_k}\CRPS(\hat V_i,\mathrm{sd}_i(c);V^{\mathrm{ref}}_i)\label{eq:nested}
\end{equation}
with the CRPS of \equationref{eq:crps}. Patients of fold $k$ never inform their own amplitude.

\paragraph{SD-normalised conformal calibration.} Let $[l_i,u_i]$ be the 5\% and 95\% quantiles of patient $i$'s draws and $\mathrm{sd}_i$ their standard deviation. On a calibration set $\mathcal C$ we compute the normalised nonconformity score of locally adaptive CQR \cite{romano2019cqr,lei2018distribution},
\begin{equation}
E_i=\frac{\max(l_i-y_i,\ y_i-u_i)}{\mathrm{sd}_i},\qquad \hat q=E_{(\lceil(|\mathcal C|+1)(1-\alpha)\rceil)},\qquad
\hat C(x)=\big[\,l-\hat q\,\mathrm{sd},\ u+\hat q\,\mathrm{sd}\,\big],
\label{eq:conformal}
\end{equation}
which guarantees marginal coverage $\ge1-\alpha$ under exchangeability. Unlike additive CQR ($\mathrm{sd}\equiv1$), the correction scales with each patient's predicted uncertainty, so the interval score rewards an SD that ranks errors correctly. Calibration is done separately for each scan length, cross-fitted over folds on ISLES'24 and leave-one-acquisition-group-out on ISLES'18. Calibration is separate per length because the error scale falls with scan length, so a pooled quantile would over-cover long scans and under-cover short ones. On ISLES'18, leaving out each acquisition group keeps calibration patients off the test patient's protocol.

\section{Experiments} \label{sec:exp}

\paragraph{Data and protocol.} ISLES'24 \cite{delarosa2024isles} (149 patients) is the development cohort and ISLES'18 \cite{hakim2021isles} (94 patients) is held out for confirmation, with no design choice using it. Each scan is truncated to 25, 30 and 35\,s and also kept at full length. The reference is the clinical $\Tmax$ and rCBF maps of the full-length acquisition. ISLES'24 is cross-fitted over five patient-level folds, and ISLES'18 is predicted by the models of every fold, and implementation details are given in \appendixref{app:impl}.

\paragraph{Comparators.} Clinical deconvolution (sSVD) applies truncated-SVD deconvolution with a 20\% singular-value threshold to the truncated scan \cite{ostergaard1996svd} and oSVD uses block-circulant SVD with a per-voxel oscillation-index threshold, which is insensitive to tracer delay \cite{wu2003osvd}. Tikhonov deconvolution \cite{calamante2003tikhonov} fixes the regularisation at 0.1 of the largest singular value, with gamma extrapolation continues each curve tail with a gamma variate before deconvolution. HemoPIC \cite{lee2026hemopic} is the original compartment-level model, in which every voxel takes its compartment's hemodynamics (region means of delay, $\log\MTT$ and $\log\mathrm{CBV}$, and the region dispersion) with the same analytic $\Tmax$ and calibration, EPPINN \cite{lee2026eppinn} fits an evidential physics-informed network per patient, with $\Tmax$ from its box residue and the same calibration.

\paragraph{Metrics and statistics.} Point accuracy is the median absolute $\Vh$ error per length, and "\textit{all}" is the median over patients of the mean error over lengths. Uncertainty is scored by the volume CRPS, the 90\% Winkler score and coverage, the Brier score of the probability of DEFUSE-3 imaging eligibility \cite{albers2018defuse3}, the Spearman correlation between predicted SD and absolute error, and the 90\% coverage of voxel $\Tmax$. Paired differences carry 95\% bootstrap confidence intervals with patients as the resampling unit.

\subsection{Point accuracy}

\begin{table}[t]
\floatconts
  {tab:point}
  {\caption{Median absolute hypoperfused-volume error (ml). Bold marks the best per column, and every paired difference favours \ours{} (95\% CI excludes zero).}}
  {\small\setlength{\tabcolsep}{3.3pt}
  \begin{tabular}{lcccccc}
  \toprule
  & \multicolumn{5}{c}{ISLES'24 (cross-fitted)} & ISLES'18 \\
  \cmidrule(lr){2-6}\cmidrule(lr){7-7}
  Method & 25\,s & 30\,s & 35\,s & full & all & all \\
  \midrule
  sSVD~\cite{ostergaard1996svd} & 61.49 & 35.21 & 26.74 & 23.82 & 41.38 & 4.67 \\
  oSVD~\cite{wu2003osvd} & 64.33 & 51.48 & 32.68 & 31.51 & 54.15 & 3.28 \\
  Tikhonov~\cite{calamante2003tikhonov} & 59.04 & 39.46 & 33.02 & 32.01 & 47.88 & 6.98 \\
  Gamma Extrapolation~\cite{thompson1964gamma} & 55.77 & 31.19 & 21.81 & 23.82 & 39.45 & 4.97 \\
  HemoPIC~\cite{lee2026hemopic} & 62.28 & 46.49 & 36.47 & 42.37 & 49.16 & 7.46 \\
  EPPINN~\cite{lee2026eppinn} & 65.32 & 36.28 & 25.71 & 23.13 & 44.54 & 3.69 \\
  \midrule
  \textbf{\ours{} (Ours)} & \textbf{13.85} & \textbf{10.75} & \textbf{11.47} & \textbf{11.92} & \textbf{13.67} & \textbf{1.63} \\
  \bottomrule
  \end{tabular}}
\end{table}

\begin{figure}[t]
\floatconts
  {fig:qual}
  {\caption{$\Tmax$ at 25\,s on the slice with the most reference-hypoperfused voxels, for patients where \ours{} beats the better comparator by a large margin. The white contour marks $\Tmax=6$\,s, and each map lists the whole-brain hypoperfused volume and its error (ml). The last column is our voxel SD of $\Tmax$.}}
  {\includegraphics[width=0.8\linewidth]{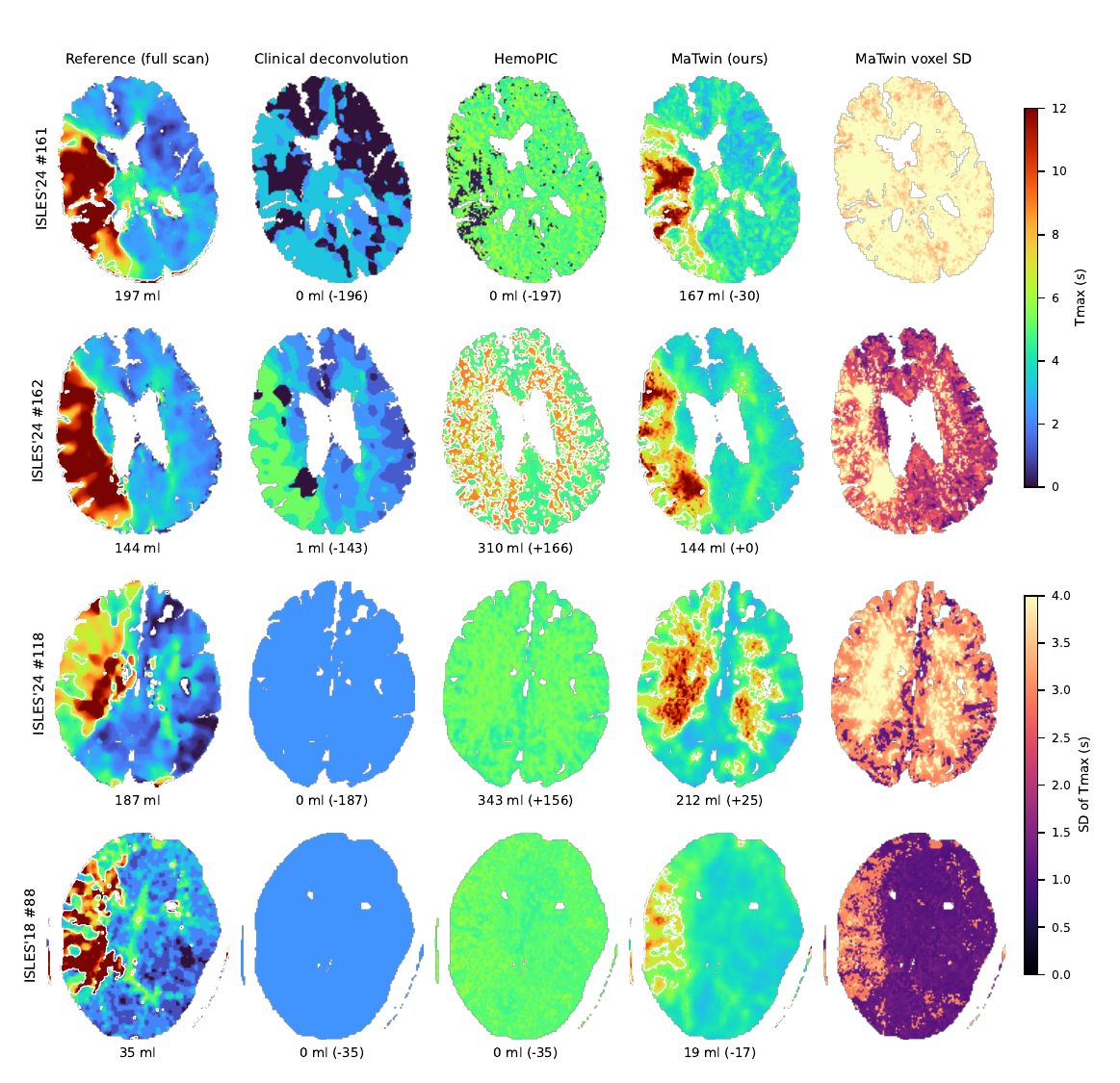}}
\end{figure}

\paragraph{Quantitative results.} \tableref{tab:point} compares the median absolute hypoperfused-volume error of all methods. HemoPIC, at its native compartment resolution, is worse than clinical deconvolution on both cohorts (49.2 vs.\ 41.4\,ml and 7.46 vs.\ 4.67\,ml, or 52.6 and 6.93\,ml with per-length calibration). Against HemoPIC, \ours{} lowers the error by 35.5\,ml (95\% CI 29.8 to 42.7) and 5.83\,ml (3.97 to 7.46). Better deconvolution does not repair truncation, since oSVD and Tikhonov regularisation are worse than sSVD on ISLES'24 (54.2 and 47.9 vs.\ 41.4\,ml), and oSVD, the best classical method on ISLES'18 (3.28\,ml), remains 1.65\,ml (0.91 to 2.65) behind \ours{}. EPPINN does not differ significantly from clinical deconvolution and remains 30.9\,ml (25.5 to 37.2) and 2.06\,ml (1.05 to 2.60) behind \ours{}. Correcting the twin through its physics cuts the error of clinical deconvolution by 67\% on ISLES'24 and 65\% on ISLES'18 (paired differences $-27.7$\,ml, 95\% CI $-34.6$ to $-22.8$, and $-3.04$\,ml, $-4.26$ to $-1.84$). The component screen in \appendixref{app:ablation} found no better variant, and \figureref{fig:length} and \figureref{fig:scatter} in \appendixref{app:extra} show the error per scan length and per patient.

\paragraph{Qualitative results.} For reference volumes of at least 20\,ml, \ours{} at 25\,s beats both clinical deconvolution and HemoPIC in 119 of 140 ISLES'24 and 12 of 19 ISLES'18 patients. \figureref{fig:qual} shows patients with a large margin. Clinical deconvolution sees almost no delay, as the bolus has not reached the affected tissue (0 to 1\,ml against 35 to 197\,ml). HemoPIC's tissue-class compartments span both hemispheres, so its maps follow grey and white matter and its volumes are all or nothing, \ours{} finds the deficit with errors of 0 to 30\,ml, and its voxel SD is highest in the affected territory.

\subsection{Uncertainty}
With SD-normalised conformal calibration, \ours{} reaches a volume CRPS of 16.97\,ml on ISLES'24 and 3.51\,ml on ISLES'18 and a 90\% Winkler score of 135.0 and 21.0\,ml, with coverage between 0.89 and 0.91. Its predicted SD ranks the volume errors (Spearman 0.43 and 0.74 at 25\,s), and 83\% and 62\% of voxel $\Tmax$ values fall inside their 90\% intervals. As \tableref{tab:range}--\tableref{tab:unc} in \appendixref{app:ablation} show, a short-range Mat\'ern field of small amplitude turns the SD-error correlation of the region-shared draw from $-0.22$ to 0.44, lowers the CRPS and raises voxel coverage from 0.74 to 0.83 (0.54 to 0.62 on ISLES'18), while conformal calibration, SD normalisation and median re-centring give the largest interval gains, and \figureref{fig:unc} in \appendixref{app:extra} evaluates it as a decision aid.

\section{Conclusion} \label{sec:disc}
We presented \ours{}, a digital twin that recovers the hypoperfused volume from truncated CTP while every map remains the output of a hemodynamic model. Its network corrects only delay, dispersion and transit time, so each correction is a checkable physical change, and it cuts the error of clinical deconvolution by about two thirds and of HemoPIC by about three quarters. Modelling the error in parameter space with a short-range Mat\'ern SPDE field and SD-normalised conformal calibration gives calibrated volume intervals, a step toward shorter, lower-dose CTP for treatment selection.

\paragraph{Limitations and future work.} The reference is the clinical software's full-scan deconvolution, not follow-up infarct, so it carries its own error. Truncation was simulated on full acquisitions, the external cohort has 94 patients, the twin assumes constant flow with exponential dispersion and residue, and we evaluate the hypoperfused volume rather than the core. On ISLES'18 the CRPS keeps falling up to $c=1$ (3.51 to 3.29\,ml), suggesting more correlated error than in development, raw 90\% coverage is 0.56 before conformal calibration, and the component screen used one seed. Future work will validate \ours{} against follow-up infarct on prospectively shortened acquisitions from more centres, add the core, and adapt the field amplitude to each site.

\clearpage
\midlacknowledgments{This study was supported by the British Council under the International Research Collaborations Programme (Grant 1203701580), as part of the International Science Partnerships Fund, which is managed by the UK Government's Department for Science, Innovation and Technology, also by the British Council's Going Global Partnerships TNE programme with Indonesia (Grant ID TNE2025-4829), and the Going Global Partnerships 2025 under the Transnational Education (TNE) Exploratory Grants scheme (Grant ID: TNE2025-4829).}

\bibliography{references}

@InProceedings{lee2026hemopic,
author="Lee, Yi-Chen
and Liu, Peirong",
editor="Yang, Guang
and Adeli, Ehsan
and de Bruijne, Marleen
and Papie{\.{z}}, Bart{\l}omiej W.
and Speidel, Stefanie
and Tiwari, Pallavi
and Zheng, Guoyan
and Yaqub, Mohammad
and Dou, Qi
and Rekik, Islem",
title="HemoPIC: A Physics-Informed Cerebral Hemodynamics Digital Twin for Brain Perfusion",
booktitle="Medical Image Computing and Computer Assisted Intervention -- MICCAI 2026",
year="2027",
publisher="Springer Nature Switzerland",
address="Cham",
pages="264--274",
isbn="978-3-032-38239-9"
}

@misc{tran2026duopic,
  title         = {{DuoPIC}: Uncertainty-Aware Voxel-Level Digital Twins of Cerebral Perfusion with Transport {PDEs} in Acute Stroke},
  author        = {Tran, Anh Duong and N. D., Quang-Anh and Pham, Toan Sy and Hoang, Trang H. and Do, Minh N. and Mai, Duy Ton and Nguyen, Huan X.},
  year          = {2026},
  eprint        = {2610.33071},
  archivePrefix = {arXiv},
  primaryClass  = {cs.CV}
}

@article{delarosa2024isles,
title = {ISLES’24: Final stroke infarct prediction with multimodal imaging and clinical data. Where do we stand?},
journal = {Medical Image Analysis},
volume = {116},
pages = {104362},
year = {2027},
issn = {1361-8415},
doi = {https://doi.org/10.1016/j.media.2026.104362},
url = {https://www.sciencedirect.com/science/article/pii/S1361841526004317},
author = {Ezequiel {de la Rosa} and Ruisheng Su and Mauricio Reyes and Evamaria O. Riedel and Hakim Baazaoui and The Anh Baran and Roland Wiest and Florian Kofler and Kaiyuan Yang and Murong Xu and Julian Deseoe and Lisa Herzog and David Robben and Mahsa Mojtahedi and Laura {van Poppel} and Lucas {de Vries} and Anthony Winder and Kimberly Amador and Nils D. Forkert and Gyeongyeon Hwang and Jiwoo Song and Dohyun Kim and Eneko Uruñuela and Annabella Bregazzi and Matthias Wilms and Hyun Yang and Jin Tae Kwak and Sumin Jung and Luan Matheus Trindade Dalmazo and Kumaradevan Punithakumar and Moona Mazher and Abdul Qayyum and Steven Niederer and Jacob Idoko and Mariana Bento and Gouri Ginde and Tianyi Ren and Juampablo Heras Rivera and Mehmet Kurt and  {Cansu Yalcin} and Adrià Casamitjana and Arnau Oliver and Xavier Lladó and Carole Frindel and Susanne Wegener and Jan S. Kirschke and Benedikt Wiestler and Bjoern Menze}
}

@article{hakim2021isles,
author = {Arsany Hakim  and Søren Christensen  and Stefan Winzeck  and Maarten G. Lansberg  and Mark W. Parsons  and Christian Lucas  and David Robben  and Roland Wiest  and Mauricio Reyes  and Greg Zaharchuk },
title = {Predicting Infarct Core From Computed Tomography Perfusion in Acute Ischemia With Machine Learning: Lessons From the ISLES Challenge},
journal = {Stroke},
volume = {52},
number = {7},
pages = {2328-2337},
year = {2021},
doi = {10.1161/STROKEAHA.120.030696},
URL = {https://www.ahajournals.org/doi/abs/10.1161/STROKEAHA.120.030696},
eprint = {https://www.ahajournals.org/doi/pdf/10.1161/STROKEAHA.120.030696}}

@article{albers2018defuse3,
author = {Gregory W. Albers  and Michael P. Marks  and Stephanie Kemp  and Soren Christensen  and Jenny P. Tsai  and Santiago Ortega-Gutierrez  and Ryan A. McTaggart  and Michel T. Torbey  and May Kim-Tenser  and Thabele Leslie-Mazwi  and Amrou Sarraj  and Scott E. Kasner  and Sameer A. Ansari  and Sharon D. Yeatts  and Scott Hamilton  and Michael Mlynash  and Jeremy J. Heit  and Greg Zaharchuk  and Sun Kim  and Janice Carrozzella  and Yuko Y. Palesch  and Andrew M. Demchuk  and Roland Bammer  and Philip W. Lavori  and Joseph P. Broderick  and Maarten G. Lansberg },
title = {Thrombectomy for Stroke at 6 to 16 Hours with Selection by Perfusion Imaging},
journal = {New England Journal of Medicine},
volume = {378},
number = {8},
pages = {708-718},
year = {2018},
doi = {10.1056/NEJMoa1713973},

URL = {https://www.nejm.org/doi/full/10.1056/NEJMoa1713973},
eprint = {https://www.nejm.org/doi/pdf/10.1056/NEJMoa1713973}
}

@article{ostergaard1996svd,
author = {Østergaard, Leif and Weisskoff, Robert M. and Chesler, David A. and Gyldensted, Carsten and Rosen, Bruce R.},
title = {High resolution measurement of cerebral blood flow using intravascular tracer bolus passages. Part I: Mathematical approach and statistical analysis},
journal = {Magnetic Resonance in Medicine},
volume = {36},
number = {5},
pages = {715-725},
doi = {https://doi.org/10.1002/mrm.1910360510},
url = {https://onlinelibrary.wiley.com/doi/abs/10.1002/mrm.1910360510},
eprint = {https://onlinelibrary.wiley.com/doi/pdf/10.1002/mrm.1910360510},
year = {1996}
}

@article{wu2003osvd,
author = {Wu, Ona and Østergaard, Leif and Weisskoff, Robert M. and Benner, Thomas and Rosen, Bruce R. and Sorensen, A. Gregory},
title = {Tracer arrival timing-insensitive technique for estimating flow in MR perfusion-weighted imaging using singular value decomposition with a block-circulant deconvolution matrix},
journal = {Magnetic Resonance in Medicine},
volume = {50},
number = {1},
pages = {164-174},
doi = {https://doi.org/10.1002/mrm.10522},
url = {https://onlinelibrary.wiley.com/doi/abs/10.1002/mrm.10522},
eprint = {https://onlinelibrary.wiley.com/doi/pdf/10.1002/mrm.10522},
year = {2003}
}

@article{thompson1964gamma,
  title   = {Indicator Transit Time Considered as a Gamma Variate},
  author  = {Thompson, Howard K. and Starmer, C. Frank and Whalen, Robert E. and McIntosh, Henry D.},
  journal = {Circulation Research},
  volume  = {14},
  number  = {6},
  pages   = {502--515},
  year    = {1964}
}

@article{lindgren2011spde,
author = {HOWARD K. THOMPSON  and C. FRANK STARMER  and ROBERT E. WHALEN  and HENRY D. MCINTOSH },
title = {Indicator Transit Time Considered as a Gamma Variate},
journal = {Circulation Research},
volume = {14},
number = {6},
pages = {502-515},
year = {1964},
doi = {10.1161/01.RES.14.6.502},
URL = {https://www.ahajournals.org/doi/abs/10.1161/01.RES.14.6.502},
eprint = {https://www.ahajournals.org/doi/pdf/10.1161/01.RES.14.6.502}}

@article{gneiting2007scoring,
author = {Gneiting, Tilmann and Raftery, Adrian E},
title = {Strictly Proper Scoring Rules, Prediction, and Estimation},
journal = {Journal of the American Statistical Association},
volume = {102},
number = {477},
pages = {359--378},
year = {2007},
publisher = {Taylor \& Francis},
doi = {10.1198/016214506000001437},


URL = { 
    
        https://doi.org/10.1198/016214506000001437
    
    

},
eprint = { 
    
        https://doi.org/10.1198/016214506000001437
    
    

}

}

@article{winkler1972interval,
author = {Winkler, Robert L.},
title = {A Decision-Theoretic Approach to Interval Estimation},
journal = {Journal of the American Statistical Association},
volume = {67},
number = {337},
pages = {187--191},
year = {1972},
publisher = {Taylor \& Francis},
doi = {10.1080/01621459.1972.10481224},


URL = { 
    
    
        https://www.tandfonline.com/doi/abs/10.1080/01621459.1972.10481224
    

},
eprint = { 
    
    
        https://www.tandfonline.com/doi/pdf/10.1080/01621459.1972.10481224
    

}

}

@inproceedings{romano2019cqr,
 author = {Romano, Yaniv and Patterson, Evan and Candes, Emmanuel},
 booktitle = {Advances in Neural Information Processing Systems},
 editor = {H. Wallach and H. Larochelle and A. Beygelzimer and F. d\textquotesingle Alch\'{e}-Buc and E. Fox and R. Garnett},
 pages = {},
 publisher = {Curran Associates, Inc.},
 title = {Conformalized Quantile Regression},
 url = {https://proceedings.neurips.cc/paper_files/paper/2019/file/5103c3584b063c431bd1268e9b5e76fb-Paper.pdf},
 volume = {32},
 year = {2019}
}

@article{lei2018distribution,
author = {Lei, Jing and G’Sell, Max and Rinaldo, Alessandro and Tibshirani, Ryan J. and Wasserman, Larry},
title = {Distribution-Free Predictive Inference for Regression},
journal = {Journal of the American Statistical Association},
volume = {113},
number = {523},
pages = {1094--1111},
year = {2018},
publisher = {Taylor \& Francis},
doi = {10.1080/01621459.2017.1307116},


URL = { 
    
        https://doi.org/10.1080/01621459.2017.1307116
    
    

},
eprint = { 
    
        https://doi.org/10.1080/01621459.2017.1307116
    
    

}

}

@article{mackay1992laplace,
    author = {MacKay, David J. C.},
    title = {A Practical Bayesian Framework for Backpropagation Networks},
    journal = {Neural Computation},
    volume = {4},
    number = {3},
    pages = {448-472},
    year = {1992},
    month = {05},
    issn = {0899-7667},
    doi = {10.1162/neco.1992.4.3.448},
    url = {https://doi.org/10.1162/neco.1992.4.3.448},
    eprint = {https://direct.mit.edu/neco/article-pdf/4/3/448/812348/neco.1992.4.3.448.pdf},
}

@inproceedings{lakshminarayanan2017ensembles,
 author = {Lakshminarayanan, Balaji and Pritzel, Alexander and Blundell, Charles},
 booktitle = {Advances in Neural Information Processing Systems},
 editor = {I. Guyon and U. Von Luxburg and S. Bengio and H. Wallach and R. Fergus and S. Vishwanathan and R. Garnett},
 pages = {},
 publisher = {Curran Associates, Inc.},
 title = {Simple and Scalable Predictive Uncertainty Estimation using Deep Ensembles},
 url = {https://proceedings.neurips.cc/paper_files/paper/2017/file/9ef2ed4b7fd2c810847ffa5fa85bce38-Paper.pdf},
 volume = {30},
 year = {2017}
}

@article{raissi2019pinn,
title = {Physics-informed neural networks: A deep learning framework for solving forward and inverse problems involving nonlinear partial differential equations},
journal = {Journal of Computational Physics},
volume = {378},
pages = {686-707},
year = {2019},
issn = {0021-9991},
doi = {https://doi.org/10.1016/j.jcp.2018.10.045},
url = {https://www.sciencedirect.com/science/article/pii/S0021999118307125},
author = {M. Raissi and P. Perdikaris and G.E. Karniadakis}
}

@article{bengio2013straight,
  title={Estimating or propagating gradients through stochastic neurons for conditional computation},
  author={Bengio, Yoshua and L{\'e}onard, Nicholas and Courville, Aaron},
  journal={arXiv preprint arXiv:1308.3432},
  year={2013}
}

@article{saver2006time,
author = {Jeffrey L. Saver },
title = {Time Is Brain—Quantified},
journal = {Stroke},
volume = {37},
number = {1},
pages = {263-266},
year = {2006},
doi = {10.1161/01.STR.0000196957.55928.ab},
URL = {https://www.ahajournals.org/doi/abs/10.1161/01.STR.0000196957.55928.ab},
eprint = {https://www.ahajournals.org/doi/pdf/10.1161/01.STR.0000196957.55928.ab}
}

@article{nogueira2018dawn,
author = {Raul G. Nogueira  and Ashutosh P. Jadhav  and Diogo C. Haussen  and Alain Bonafe  and Ronald F. Budzik  and Parita Bhuva  and Dileep R. Yavagal  and Marc Ribo  and Christophe Cognard  and Ricardo A. Hanel  and Cathy A. Sila  and Ameer E. Hassan  and Monica Millan  and Elad I. Levy  and Peter Mitchell  and Michael Chen  and Joey D. English  and Qaisar A. Shah  and Frank L. Silver  and Vitor M. Pereira  and Brijesh P. Mehta  and Blaise W. Baxter  and Michael G. Abraham  and Pedro Cardona  and Erol Veznedaroglu  and Frank R. Hellinger  and Lei Feng  and Jawad F. Kirmani  and Demetrius K. Lopes  and Brian T. Jankowitz  and Michael R. Frankel  and Vincent Costalat  and Nirav A. Vora  and Albert J. Yoo  and Amer M. Malik  and Anthony J. Furlan  and Marta Rubiera  and Amin Aghaebrahim  and Jean-Marc Olivot  and Wondwossen G. Tekle  and Ryan Shields  and Todd Graves  and Roger J. Lewis  and Wade S. Smith  and David S. Liebeskind  and Jeffrey L. Saver  and Tudor G. Jovin },
title = {Thrombectomy 6 to 24 Hours after Stroke with a Mismatch between Deficit and Infarct},
journal = {New England Journal of Medicine},
volume = {378},
number = {1},
pages = {11-21},
year = {2018},
doi = {10.1056/NEJMoa1706442},

URL = {https://www.nejm.org/doi/full/10.1056/NEJMoa1706442},
eprint = {https://www.nejm.org/doi/pdf/10.1056/NEJMoa1706442}
}

@article{wintermark2010fda,
  author  = {Wintermark, Max and Lev, Michael H.},
  title   = {{FDA} Investigates the Safety of Brain Perfusion {CT}},
  journal = {American Journal of Neuroradiology},
  volume  = {31},
  number  = {1},
  pages   = {2--3},
  year    = {2010},
  doi     = {10.3174/ajnr.A1967}
}

@article{borst2015acquisition,
    doi = {10.1371/journal.pone.0119409},
    author = {Borst, Jordi AND Marquering, Henk A. AND Beenen, Ludo F. M. AND Berkhemer, Olvert A. AND Dankbaar, Jan Willem AND Riordan, Alan J. AND Majoie, Charles B. L. M. AND on behalf of the MR CLEAN investigators},
    journal = {PLOS ONE},
    publisher = {Public Library of Science},
    title = {Effect of Extended CT Perfusion Acquisition Time on Ischemic Core and Penumbra Volume Estimation in Patients with Acute Ischemic Stroke due to a Large Vessel Occlusion},
    year = {2015},
    month = {03},
    volume = {10},
    url = {https://doi.org/10.1371/journal.pone.0119409},
    pages = {1-18},
    number = {3}
}

@article{calamante2003tikhonov,
author = {Calamante, Fernando and Gadian, David G. and Connelly, Alan},
title = {Quantification of bolus-tracking MRI: Improved characterization of the tissue residue function using Tikhonov regularization},
journal = {Magnetic Resonance in Medicine},
volume = {50},
number = {6},
pages = {1237-1247},
doi = {https://doi.org/10.1002/mrm.10643},
url = {https://onlinelibrary.wiley.com/doi/abs/10.1002/mrm.10643},
eprint = {https://onlinelibrary.wiley.com/doi/pdf/10.1002/mrm.10643},
year = {2003}
}

@inproceedings{lee2026eppinn,
author="Lee, Junhyeok
and Choi, Minseo
and Jang, Han
and Jeon, Young Hun
and Eum, Heeseong
and Jang, Joon
and Sohn, Chul-Ho
and Choi, Kyu Sung",
editor="Yang, Guang
and Adeli, Ehsan
and de Bruijne, Marleen
and Papie{\.{z}}, Bart{\l}omiej W.
and Speidel, Stefanie
and Tiwari, Pallavi
and Zheng, Guoyan
and Yaqub, Mohammad
and Dou, Qi
and Rekik, Islem",
title="Evidential Perfusion Physics-Informed Neural Networks with Residual Uncertainty Quantification",
booktitle="Medical Image Computing and Computer Assisted Intervention -- MICCAI 2026",
year="2027",
publisher="Springer Nature Switzerland",
address="Cham",
pages="260--270",
isbn="978-3-032-38079-1"
}

\appendix

\section{Implementation details}
\label{app:impl}

The method is implemented in PyTorch and runs on a single NVIDIA RTX 3090 (24\,GB). Stage~1 uses AdamW (learning rate $2\times10^{-3}$, weight decay $10^{-4}$) for up to 30 epochs with 4096 random voxels per package and step. Stage~2 uses Adam (learning rate $10^{-2}$) for 8 epochs. Jacobians use finite-difference steps of 0.25\,s for $\tau$ and 0.05 for $\log\beta$ and $\log\MTT$. ISLES'24 is split into five patient-level folds. Within each, 15\% of the training patients are held out for early stopping, and calibration offsets and the amplitude $c$ use training folds only. Each fold is trained with three seeds, giving 15 models. The five folds of one seed train and evaluate in about 40 minutes. Prediction uses 50 draws per model. 

\figureref{fig:kernel} illustrates the twin's analytic $\Tmax$. The dispersed residue $h(t)\propto e^{-t/\MTT}-e^{-t/\beta}$ peaks at $t^\star(\beta,\MTT)$, which grows with both dispersion and transit time. For $\MTT=4$\,s, raising $\beta$ from 0.5 to 6\,s moves the peak from 1.2 to 4.9\,s, so a dispersed, collateral-fed voxel can cross the 6\,s threshold with little arrival delay.

\begin{figure}[h]
\floatconts
  {fig:kernel}
  {\caption{Illustration of the twin's residue kernel, computed with the model's own functions. Left, peak-normalised kernels for $\MTT=4$\,s with their peaks $t^\star$ marked. Right, $t^\star$ as a function of dispersion for three transit times.}}
  {\includegraphics[width=\linewidth]{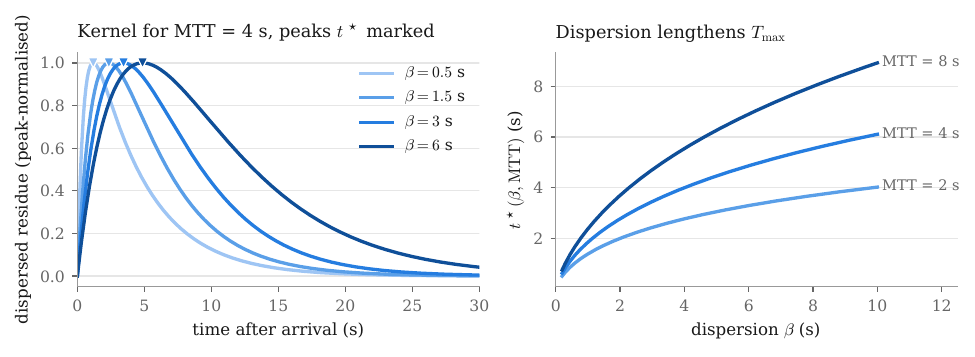}}
\end{figure}

\section{Ablation studies} \label{app:ablation}
\paragraph{Component screen.} Fifteen configurations around the selected model were trained with one seed and ranked by ISLES'24 "\textit{all}" error under a rule fixed before the screen, with ties broken toward the simpler model (13.91\,ml for the selected model). Variants changed one factor at a time, namely the feature set (twin only, curves only), per-length calibration, depth (four hidden layers), a region graph network, the minimum-norm weight (0 and 1), the volume weight (0 and 0.05), and measurement-model variants (features read from the twin's simulated curve by clinical deconvolution, alone or with stochastic inlet noise or collateral exchange between regions). None was better. Curve-only features, $\lambda_{\min}=0$ and $\lambda_{\mathrm{vol}}=0.05$ were significantly worse, four layers borderline worse, and a region graph network and $\lambda_{\min}=1$ tied and were dropped for simplicity, as were the remaining tied variants.

\paragraph{Spatial structure of the error.} At the learned regional SD ($c=1$), every Mat\'ern range improves on the region-shared draw on ISLES'24, and shorter ranges are better (Brier 0.288 for region-shared, 0.195 at 40\,mm, 0.144 at 5\,mm), as shown in \tableref{tab:range}. The SD-error correlation, however, remains negative until the correlated amplitude is reduced. At $c=0.25$ it becomes 0.44 and the conformal 90\% width falls from 175.6 to 119.3\,ml. The nested CRPS selection chose $c=0.25$ in all five folds, and the ISLES'24 volume CRPS is 17.30\,ml without correlated error, 16.97 at $c=0.25$, 17.65 at 0.5 and 19.22 at 1. On ISLES'18, which does not inform the selection, it is 3.58, 3.51, 3.33 and 3.29\,ml. \figureref{fig:matern} shows why the region-shared draw fails. HemoPIC's compartments are defined by tissue class, so one offset per compartment paints interleaved grey- and white-matter patches across both hemispheres, whereas a Mat\'ern field varies smoothly over a length set by $\rho$.

\begin{figure}[h]
\floatconts
  {fig:matern}
  {\caption{Illustration of one unit-variance draw of the correlated error on the axial slice of ISLES'24 patient 162, for the region-shared draw and for Mat\'ern fields of increasing range, sampled with the model's spectral sampler on the CT grid.}}
  {\includegraphics[width=\linewidth]{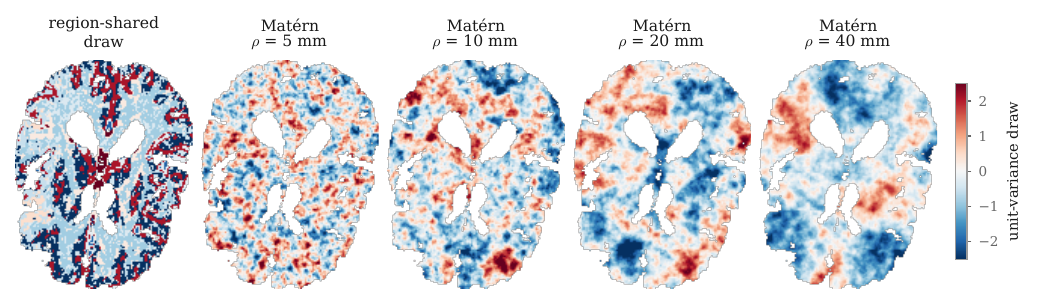}}
\end{figure}

\begin{table}[h]
\floatconts
  {tab:range}
  {\caption{Range and amplitude of the correlated correction error on ISLES'24 at 25\,s (20 draws per model).}}
  {\small
  \begin{tabular}{lcccc}
  \toprule
  Correlated error & $c$ & Brier & SD-error Spearman & Conformal 90\% width (ml) \\
  \midrule
  Region-shared draw & 1 & 0.288 & $-0.22$ & 175.6 \\
  Mat\'ern, 40\,mm & 1 & 0.195 & $-0.21$ & 166.8 \\
  Mat\'ern, 20\,mm & 1 & 0.156 & $-0.11$ & 150.8 \\
  Mat\'ern, 10\,mm & 1 & 0.150 & $-0.13$ & 144.7 \\
  Mat\'ern, 5\,mm & 1 & 0.144 & $-0.12$ & 140.5 \\
  Mat\'ern, 20\,mm & 0.5 & 0.087 & 0.09 & 145.4 \\
  Mat\'ern, 20\,mm & 0.25 & \textbf{0.066} & \textbf{0.44} & \textbf{119.3} \\
  \bottomrule
  \end{tabular}}
\end{table}

\begin{table}[h]
\floatconts
  {tab:winkler}
  {\caption{Single-component ablation of the volume intervals, as the mean 90\% Winkler score (ml) and coverage over all lengths. Each row removes one component of \ours{}, and bold marks the best Winkler score among calibrated rows.}}
  {\small
  \begin{tabular}{lcccc}
  \toprule
  & \multicolumn{2}{c}{ISLES'24} & \multicolumn{2}{c}{ISLES'18} \\
  \cmidrule(lr){2-3}\cmidrule(lr){4-5}
  Method & Winkler & Coverage & Winkler & Coverage \\
  \midrule
  \ours{} \textit{w/o} twin posterior & 145.8 & 0.90 & 22.4 & 0.90 \\
  \ours{} \textit{w/o} Mat\'ern field & 136.1 & 0.89 & 22.9 & 0.90 \\
  \ours{} \textit{w/o} median re-centring & 208.9 & 0.89 & \textbf{18.8} & 0.90 \\
  \ours{} \textit{w/o} SD normalisation & 147.2 & 0.90 & 30.5 & 0.90 \\
  \ours{} \textit{w/o} conformal calibration & 187.9 & 0.70 & 42.0 & 0.55 \\
  \midrule
  \textbf{\ours{} (Ours)} & \textbf{135.0} & \textbf{0.90} & 21.0 & \textbf{0.90} \\
  \bottomrule
  \end{tabular}}
\end{table}

\paragraph{Single-component ablation.}
\tableref{tab:winkler} and \tableref{tab:unc} remove one component of \ours{} at a time. Calibration matters most. Without conformal calibration the raw 90\% intervals cover only 0.70 and 0.55 of patients, and without SD normalisation the Winkler score rises by 12.2 and 9.5\,ml. Median re-centring is needed on ISLES'24, where the Winkler score rises from 135.0 to 208.9\,ml without it, although on ISLES'18 it costs 2.2\,ml. Removing the twin posterior raises the Winkler score by 10.8 and 1.4\,ml and the CRPS on both cohorts. Without the Mat\'ern field the CRPS rises to 17.30 and 3.58\,ml, the ISLES'24 Brier score rises from 0.073 to 0.084, and voxel coverage falls from 0.83 to 0.74 and from 0.62 to 0.54, although the SD then ranks the ISLES'24 errors slightly better (0.47 vs.\ 0.43).

\begin{table}[h]
\floatconts
  {tab:unc}
  {\caption{Single-component ablation of the sampled uncertainty (50 draws per model). CRPS (ml) is over all lengths, the other columns at 25\,s. Cov$_{\mathrm{vox}}$ is the 90\% coverage of voxel $\Tmax$. \textbf{Bold} and \underline{underline} mark the best and second-best per column, respectively.}}
  {\small\setlength{\tabcolsep}{3.6pt}
  \begin{adjustbox}{max width=\linewidth}\begin{tabular}{lcccc|cccc}
  \toprule
  & \multicolumn{4}{c|}{ISLES'24} & \multicolumn{4}{c}{ISLES'18} \\
  Method & CRPS\,$\downarrow$ & Brier\,$\downarrow$ & Spearman\,$\uparrow$ & Cov$_{\mathrm{vox}}$\,$\uparrow$ & CRPS\,$\downarrow$ & Brier\,$\downarrow$ & Spearman\,$\uparrow$ & Cov$_{\mathrm{vox}}$\,$\uparrow$ \\
  \midrule
  \ours{} \textit{w/o} twin posterior & 17.62 & \underline{0.074} & 0.42 & \underline{0.79} & 3.61 & \underline{0.094} & \textbf{0.75} & \underline{0.60} \\
  \ours{} \textit{w/o} Mat\'ern field & \underline{17.30} & 0.084 & \textbf{0.47} & 0.74 & 3.58 & 0.095 & 0.70 & 0.54 \\
  \ours{} \textit{w/o} median re-centring & \textbf{16.97} & 0.088 & \underline{0.44} & \textbf{0.83} & \textbf{3.49} & \textbf{0.079} & \underline{0.74} & \textbf{0.62} \\
  \midrule
  \textbf{\ours{} (Ours)} & \textbf{16.97} & \textbf{0.073} & 0.43 & \textbf{0.83} & \underline{3.51} & 0.099 & \underline{0.74} & \textbf{0.62} \\
  \bottomrule
  \end{tabular}\end{adjustbox}}
\end{table}

\paragraph{A non-identifiable alternative.} We also tried to learn the amplitude per voxel, $c(\bm x_\vox)\in\R^3$, by minimising the sample CRPS of re-centred straight-through volumes through the physics. Validation CRPS never improved on the fixed amplitude, and the learned per-parameter scales drifted between 0.04 and 1.4. A volume error does not reveal whether delay, dispersion or transit time caused it, so three per-voxel amplitudes cannot be identified from volume supervision. The single nested-CRPS amplitude is the identifiable alternative.

\section{Additional results}
\label{app:extra}

\paragraph{Error per scan length.} \figureref{fig:length} plots the rows of \tableref{tab:point} per scan length. Every comparator improves as the scan lengthens, from 55 to 65\,ml at 25\,s to 23 to 42\,ml at full length on ISLES'24, while \ours{} stays between 10.8 and 13.9\,ml at every length. On ISLES'18 \ours{} stays between 1.4 and 1.7\,ml, below every comparator at every length.

\begin{figure}[h]
\floatconts
  {fig:length}
  {\caption{Median absolute hypoperfused-volume error per scan length on ISLES'24 (left) and ISLES'18 (right).}}
  {\includegraphics[width=\linewidth]{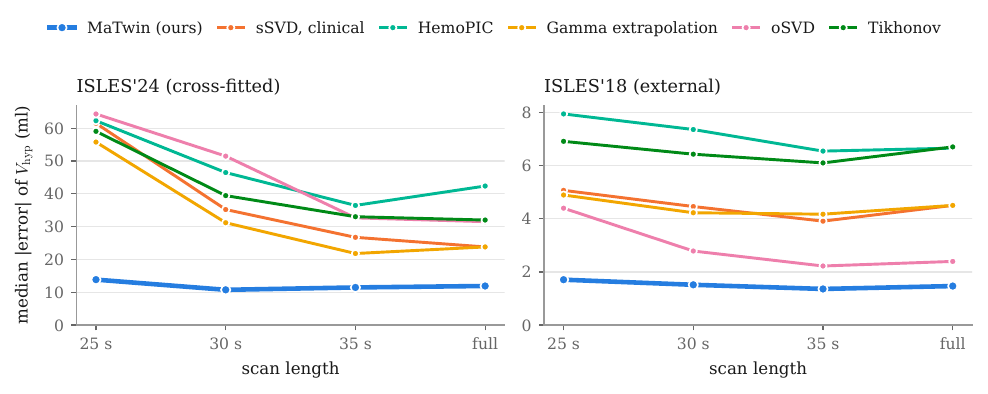}}
\end{figure}

\paragraph{Per-patient volumes.} \figureref{fig:scatter} shows every ISLES'24 patient at 25\,s. Clinical deconvolution reports almost no hypoperfusion for many patients with large reference volumes, and HemoPIC's compartment volumes scatter widely around the identity line. \ours{} follows the identity line and underestimates only some of the largest volumes.

\begin{figure}[h]
\floatconts
  {fig:scatter}
  {\caption{Predicted against reference hypoperfused volume at 25\,s for the 149 ISLES'24 patients. The dashed line is the identity.}}
  {\includegraphics[width=\linewidth]{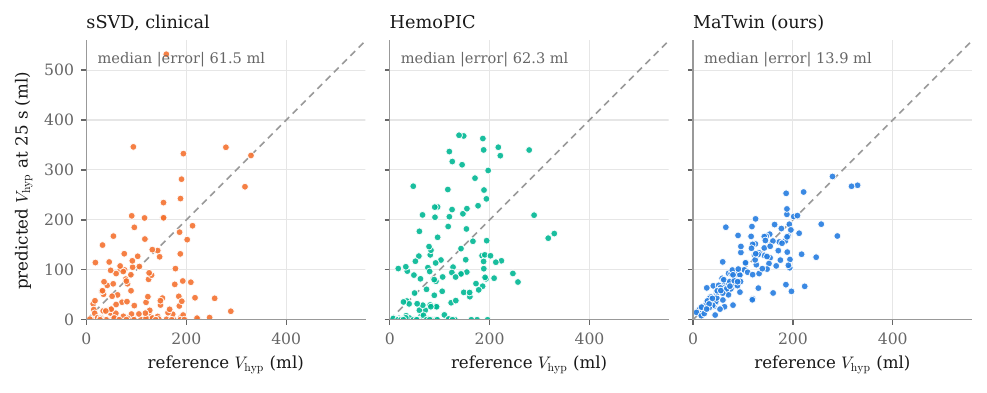}}
\end{figure}

\paragraph{Uncertainty.} \figureref{fig:unc} asks whether the uncertainty supports decisions. If the patients with the largest predicted SD at 25\,s were referred for a full scan, referring 20\% of them would lower the mean error of the rest to 0.74 of its value on ISLES'24 and to 0.50 on ISLES'18, against 0.51 and 0.35 for an oracle that knows the errors. On ISLES'24 the gain levels off beyond about 30\%. The predicted probability of thrombectomy eligibility is reliable, with an expected calibration error (ECE), the mean gap between predicted and observed eligibility over five probability bins, of 0.024 on ISLES'24 and 0.084 on ISLES'18 over all scan lengths. On ISLES'24 patients are eligible slightly more often than predicted, and the sparse middle bins of ISLES'18 have wide confidence intervals.

\begin{figure}[h]
\floatconts
  {fig:unc}
  {\caption{Uncertainty of \ours{} as a decision aid. Left, mean absolute error of the patients kept when those with the largest predicted SD at 25\,s are referred, against an oracle ranking by the true error. Right, reliability of the predicted eligibility probability over all scan lengths, with 95\% Wilson intervals and markers sized by the number of patients.}}
  {\includegraphics[width=\linewidth]{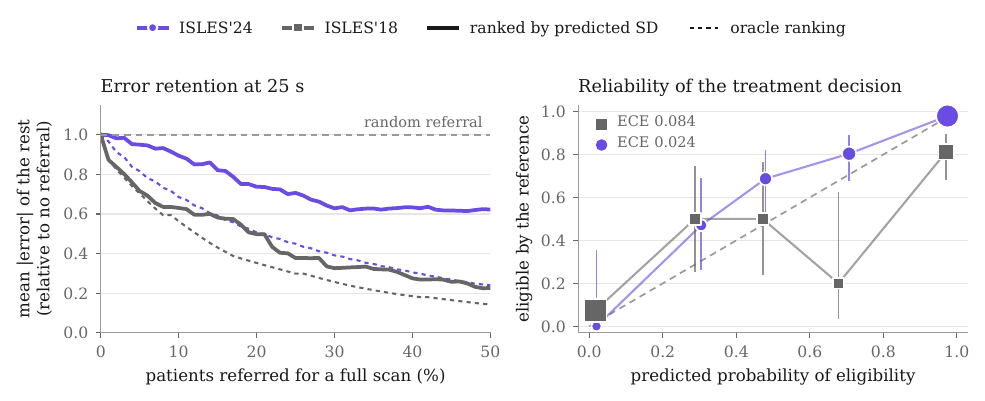}}
\end{figure}

\end{document}